# A Lightweight, Low-power-cost Rotary Electroadhesive Clutch for Wearable Devices

Deyu Yang[1,2], Chenyang Sun[3], *Member, IEEE*, Bin Zhong[3], Quan Xiong[1], Daiyue Wei[1,3], Mingming Zhang*[3], *Senior Member, IEEE*, Hongqiang Wang*[1,2], *Senior Member, IEEE*

***Abstract*—Clutches serve as fundamental components in mechanical systems, enabling selective modulation of power transmission pathways through engagement and disengagement—thereby substantially reducing the space, weight, and cost requirements associated with multiple motors. Their significance is particularly pronounced in weight-sensitive applications such as wearable robotics and mobile platforms. Nevertheless, conventional clutch technologies (predominantly electromagnetic or magnetorheological variants) continue to present critical limitations regarding excessive mass and prohibitive power consumption. To address these constraints, this work introduces the integration of electrostatic adhesive pads into rotary clutch architecture (REAClutch). Leveraging ultrathin polymer films as primary structural materials, the resulting clutch exhibits inherently lightweight and compact characteristics. Our prototype implementation achieves a total mass of merely 60 g while sustaining a 60 N payload under 325 V actuation, with operational power consumption limited to 6 mW. The system demonstrates rapid engagement capabilities, with response times approximating 56 ms. Experimental validation through integration into a cable-driven ankle exoskeleton successfully demonstrated precise control of dorsiflexion and plantarflexion actuation. These results strongly validate the functional feasibility of REAClutch while highlighting its considerable promise for lightweight wearable applications.**

## I. INTRODUCTION

Clutches have been extensively adopted in robotics to enhance actuation versatility since they can shift power transmission approaches by engaging and disengaging the load to the power system [1-3]. For instance, clutches enable hybrid actuation schemes that are capable of providing a large range of torques and speeds by intentionally selecting gear ratios [4]. They allow geared actuators’ back-drive and passive joint movement by disengaging and diminishing the energy cost in force transmission by engaging springs [5, 6]. Clutches enable a single actuator to power multiple degrees of freedom (DOFs) [7, 8], saving the weight, size, cost, and power consumption of the system resulting from the bulky, large, and expensive multiple motors. They become promising options for the actuation and transmission in bipedal robots [9], haptic devices [10], and wearable robotic devices [11-13].

Although many clutches have been developed based on various mechanisms [1, 14-16], their performances are still insufficient to support a high-efficiency, lightweight, and compact robot (e.g., wearable robotics). For instance, active electromagnetic clutches possess a relatively low torque density and large mass [17]. Active magnetorheological clutches are ponderosity and need continuous power to stay active, although they can generate large torques [18, 19]. Passive locking clutches usually compromise kinematics and controllability, and typically need customized designs corresponding to specific applications [20]. They are not capable of changing stiffness rapidly and automatically.

The emerging electrostatic adhesion (EA) technique represents a promising approach for achieving controllable adhesion through electrostatic field modulation [21, 22]. The EA phenomenon happens between an EA pad and a conducting surface (see Fig. 1a) when a high voltage is applied to the electrodes within the pad and charges are induced [23]. Crucially, while initial charge accumulation necessitates high voltage, the system exhibits significantly reduced power requirements during adhesion sustenance. Leveraging polymer-based materials (e.g., polyimide) enables intrinsic lightweight characteristics. Adhesive states can be rapidly toggled via straightforward electrical actuation. Beyond fundamental advantages of adaptability and reduced mechanical complexity compared to conventional methods [21], these attributes collectively position EA as an ideal solution for robotic adhesion systems.

This work was supported in part by the Natural Science Foundation of China under Grant 52275021 and Grant 52675022, in part by the National Key R&D Program of China 2026YFF1500900, in part by the Natural Science Foundation of Guangdong Province of China under Grant 2024A1515010183, in part by the Guangdong-Hong Kong-Macao Joint Innovation Program under Grant 2026A0505050003, in part by 2025 Shenzhen-Hong Kong-Macau Science and Technology Program (Category C) under Grant SGCX20250526153900001, and in part by Guangdong Provincial Research Support Program under Grant 2019QN01Z733.

Deyu Yang, Chenyang Sun, Bin Zhong, Quan Xiong, Daiyue Wei, Hongqiang Wang, and Mingming Zhang are with the following affiliations:

1. Department of Mechanical and Energy Engineering, Southern University of Science and Technology, Shenzhen, 518055, China.
2. Shanghai Dianji Dynamics Technology Co., Ltd., Shanghai, China.
3. Shenzhen Key Laboratory of Smart Healthcare Engineering, Guangdong Provincial Key Laboratory of Advanced Biomaterials, Department of Biomedical Engineering, Southern University of Science and Technology, Shenzhen 518055, China.

Corresponding authors of this work are Hongqiang Wang (e-mail: wanghq6@sustech.edu.cn) and Mingming Zhang (e-mail: zhangmm@sustech.edu.cn).

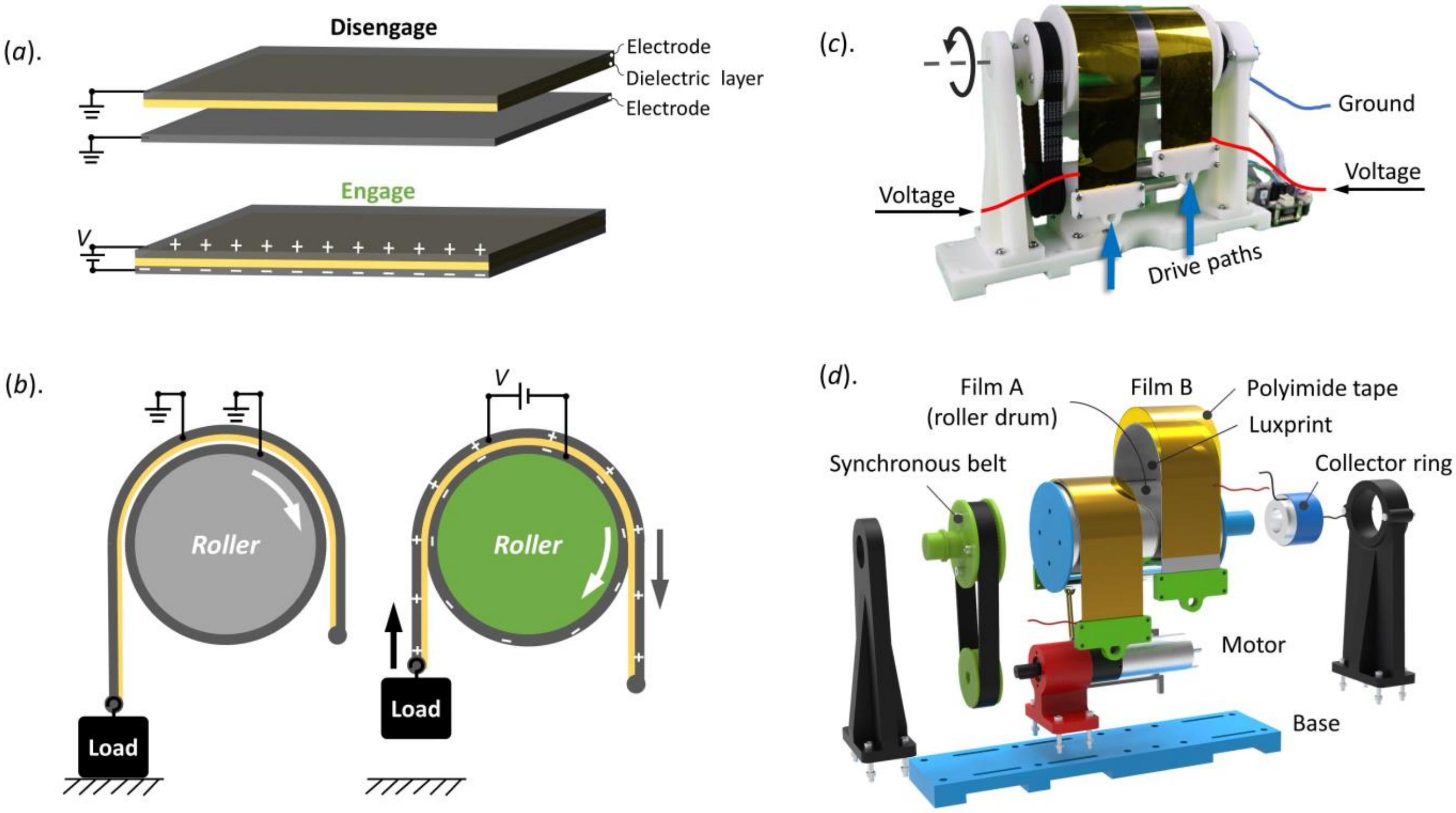

Fig.1. Principle and configuration of the proposed REAClutch. (a) Schematic illustrating the fundamental principle of electrostatic adhesion employed; (b) Operating mechanism depicting the transition of REAClutch between disengaged and engaged states; (c) Photograph of the fabricated REAClutch prototype; (d) Exploded assembly view revealing the internal components and their spatial relationships.

Consequently, substantial efforts have focused on developing EA clutches for wearable robotics [24]. For example, Ramachandran, et al. [25] developed a lightweight, textile-based haptic device composed of adhesive clutches to constrain human body movement when activated at only 1 mW power level. Similar, Diller, et al. [20] describes a lightweight, low-power clutch to control spring engagement in an ankle exoskeleton. It can deliver an assistive torque of up to 7.3 *N*m with 0.6 mW power consumption. These EA clutches typically adopt a linear manner, and hence the stroke (the relative displacement distance during disengagement) is limited (approximately 27-95 mm) [20, 25-29]. This stroke restriction fundamentally challenges one-to-many power transmission architectures due to constrained displacement capability and temporal engagement cycles.

A rotary electrostatic adhesion clutch is proposed in this work, based on EA techniques and designated as REAClutch (Fig. 1b). This clutch design comprises two electrode pads: one is rigidly fixed to a motor-driven roller drum (Film A), while the other electrode foil (Film B, connected to the output load) remains unconstrained on the drum surface when the clutch is disengaged. Upon engagement, Film B adheres to the drum and co-rotates synchronously with it. Crucially, the rotary configuration facilitates theoretically unbounded continuous relative displacement between the two electrodes. Consequently, a single motor can selectively engage any one of multiple REAClutch units independently at arbitrary time points. This fundamental characteristic enables the independent control of multiple parallel clutch modules using a single motor.

This work presents the design and development of a novel rotary EA clutch. The proposed clutch exhibits three key advantages: (1) extremely low power consumption (6 mW during operation), (2) low material cost (approximately $6.20 for the essential EA components), and (3) lightweight construction (total mass: 60 g). Functionally, the prototype demonstrates a rapid response, generating a holding force exceeding 60 N within a mere 56 ms. Initial experimental validation conducted on an ankle exoskeleton integrating the REAClutch successfully verifies the feasibility and potential utility of this design for wearable applications. Given these characteristics, the proposed clutch architecture is anticipated to offer significant benefits across diverse domains, including wearable robotics, mobile robots, industrial automation, and broader robotics applications.

The remainder of this paper is structured as follows. Section II delineates the operating principle, mechanical design and fabrication procedure of the REAClutch, along with the modeling of its transmission system. Subsequently, Section III describes the experimental setup, evaluation methodology, and presents the corresponding results. Finally, concluding remarks are provided in Section IV.

## II. DESIGN AND MODELING

### *A. Working Principle*

To further clarify the physical mechanism of electrostatic adhesion in REAClutch, it is necessary to elaborate on the charge dynamics and dielectric polarization processes that underpin the adhesion force generation. When a high voltage is applied across the two metal film electrodes, the dielectric layer sandwiched between them undergoes polarization: the polar molecules in the dielectric align with the external electric field, inducing bound charges on the dielectric surfaces adjacent to the electrodes. This polarization effect enhances the charge density accumulated on the electrode surfaces—specifically, negative charges accumulate on the electrode connected to the negative terminal of the power supply, while positive charges accumulate on the opposite electrode. Because of the coulomb force, there is adhesion between the two electrodes (see Fig. 1a), and the ideal adhesion can be calculated by:

$$F_a = \frac{\varepsilon_r \varepsilon_0 A V^2}{2d^2} \tag{1}$$

where $V$ is the applied voltage, $A$ is the overlap area of the electrodes, $d$ is the distance between the two electrodes (thickness of the dielectric layer), $\varepsilon_0$ is the dielectric constant of vacuum, and $\varepsilon_r$ is the relative dielectric constant of the dielectric layer material.

Notably, the ideal parallel-plate capacitor model (equation 1) relies on three key assumptions:

1) The dielectric layer is uniformly thick and free of defects (e.g., air bubbles or pinholes);

2) The electrode surfaces are perfectly flat and parallel, with no roughness-induced air gaps;

3) The edge effects of the capacitor (charge accumulation at electrode edges) are negligible.

In practical operation, these assumptions may be affected by local surface roughness, slight nonuniformity of the dielectric coating, imperfect interfacial contact, and edge-field effects. These factors can introduce minor deviations between the ideal electrostatic adhesion force and the actual interfacial normal force.

When one electrode tends to move relative to the other, the electrostatic adhesion force generated between the electrode-dielectric interfaces acts as a normal force. This normal force further induces a static friction force at the contact surface, whose magnitude is proportional to the electrostatic adhesion force:

$$f = \mu_s F_a \tag{2}$$

where $\mu_s$ is the static friction coefficient between the dielectric layer and the electrode. This coefficient characterizes the conversion of the electrostatic normal adhesion into tangential load-bearing capability.

In practice, the effective frictional transmission may be slightly influenced by surface roughness, local contact pressure, and interfacial sliding conditions. Therefore, $\mu_s$ was experimentally measured and used in the theoretical calculation described below. It is this friction force that resists the relative motion of the two electrodes, transforming the original parallel-plate capacitor (a passive electrical component) into a functionally active EA clutch.

To release the clutch, we simply turn off the high-voltage power supply: the accumulated charges on the electrode surfaces rapidly dissipate, causing the electrostatic adhesion force to drop to near zero within milliseconds. As a result, the normal force at the interface vanishes, and the friction force is reduced to residual levels, allowing the two electrodes to slide freely relative to each other and thus releasing the load without additional resistance. By placing the EA clutch between the actuation and a payload, the EA clutch can be controlled to transmit power or release the load.

## *B. Design and Fabrication*

The photograph of REAClutch is shown in Fig. 1c. REAClutch consists of a flexible EA clutch and a rotating mechanism, as shown in Fig. 1d. The two electrode films of the flexible EA clutch are made of aluminum-PET films. One of the electrode films (Film A) was stuck on a roller drum (diameter: 80 mm) by double-sided adhesive. This film electrode rotates along with the roller drum. The other film electrode (Film B) was coated with a 30 µm thick material (Luxprint) of a relatively high dielectric constant (35 [30]). The back of this film was strengthened by polyimide tape. This film electrode was placed as an inverted U shape on the rotating electrode (Film A). One side of Film B was connected to the load, and the other side was connected to a rubber band. The rubber band provided a prestress to prevent the film electrode from unfavorable wrinkling of Film B. When the voltage was applied, Film B adhered to Film A and they together rotated with the motor, and simultaneously Film B linearly pulled the load up (see Fig. 1b). If the power was cut off, the load pulls Film B back to the initial position. The rubber band could limit the maximum position of Film B and avoid the disintegration of REAClutch.

TABLE I. SPECIFICATION OF THE REACLUTCH AND COMPARISON WITH OTHER CLUTCHES

| Description | REAClutch | Electroadhesive clutch [18] | Electromagnetic clutch [15] | Magnetorheological clutch [1] |
|---|---:|---:|---:|---:|
| Transmission form | Rotatory | Linear | Rotatory | Rotatory |
| Relative displacement of two components (cm) | 13 (with load) | 2.7 | Infinite rotation | Infinite rotation |
| Mass (kg) | 0.06 | 0.026 | 0.1 | 4.5 |
| Output force or torque | 60 N (2.4 Nm) | 100 N | 0.75 Nm | 75 Nm |
| Speed (mm/s) | 24 | 10 | N/A | N/A |
| Response time (ms) | 56 | 29.5 ± 12.0 | N/A | A closed loop rise time of approximately 10 ms |
| Release time (ms) | 23 | 29.7 ± 15.9 | N/A | |
| Power consumption (mW) | 6 | 0.6 | 3140 | 1000 |

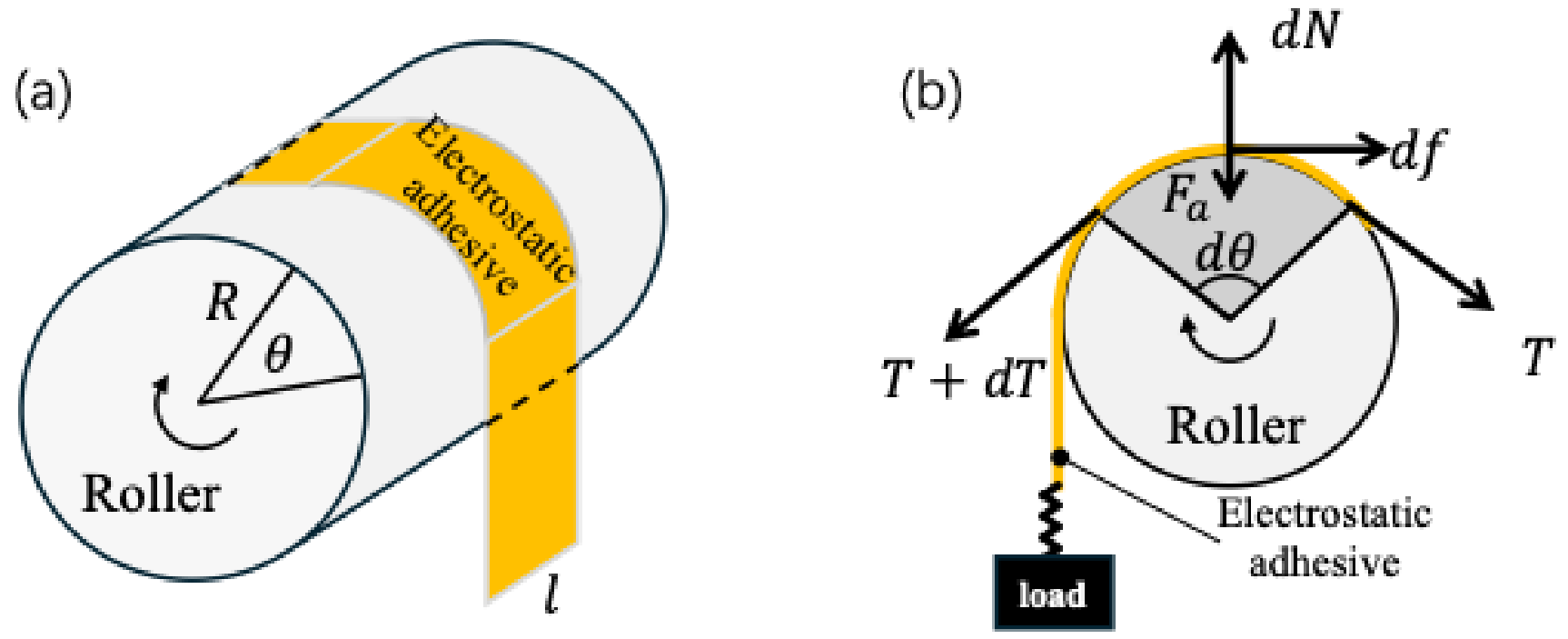

Fig.2. The equivalent model of the motor-clutch-load system. (a) Model of the roller and electrostatic adhesive. (b) The infinitesimal elements of the rotor surface force.

The roller drum is driven by a synchronous belt (S3M) transmission at the gear ratio of 60:44. The motor is a Maxon motor (305030) driven by DC voltage (24 V). There was a 51-ratio gearbox installed on the output shaft of motor. To prevent the wire from entangling during the rotation of the roller drum, we used a collector ring to connect the rotating electrode to a high-voltage power supply (Model 615-10, Trek).

Within this transmission system, the REAClutch component exhibits a remarkably compact profile, with a mass of merely 60 g and a thickness of below 100 μm. The integrated actuation system—comprising the REAClutch, driving motor, and reduction gearbox—occupies a compact volume of 21×19×8 cm while maintaining a total mass of 1.8 kg. Comprehensive performance metrics for this clutch, benchmarked against conventional alternatives, are systematically summarized in Table I.

## *C. Modeling of Transmission System*

The driving force for load actuation stems from friction between the electrostatic adhesive film and the rotor (Fig. 2(a)). To analyze force transmission, the rotor surface force is discretized into infinitesimal elements, with force balance conducted on a single element under equilibrium (Fig. 2(b)). The horizontal force balance relates film tension variation to statics friction, following Coulomb’s law:

$$(T + dT)\cos\left(\frac{d\theta}{2}\right) = Tcos\left(\frac{d\theta}{2}\right) + df \tag{3}$$

$$df = \mu_s dN \tag{4}$$

where $T$ is film tension at angle $\theta$, and $dN$ denotes differential normal support force.

The normal support force balances the tangential tension component and electrostatic adhesion pressure $f_a = \frac{F_a}{\pi l R}$, $l$ denotes the width of the film and $R$ is the radiusof the rotor:

$$(T + dT)\sin\left(\frac{d\theta}{2}\right) + Tsin\left(\frac{d\theta}{2}\right) + f_a lRd\theta = dN \tag{5}$$

Performing a first-order Taylor expansion on equation (3) and (5), we obtain:

$$dT = \mu_s dN \tag{6}$$

$$Td\theta + f_a lRd\theta = dN \tag{7}$$

Based on the initial condition $T(0) = T_{hold}$, and combining with equation (1) and (5) – (7), we solve the differential equation and obtain:

$$T_{load} = F_a \frac{e^{\mu_s \pi} - 1}{\pi} + T_{hold}e^{\mu_s \pi} = \frac{\varepsilon_r \varepsilon_0 AV^2(e^{\mu_s \pi} - 1)}{2d^2\pi} + T_{hold}e^{\mu_s \pi} \tag{8}$$

where $T_{load}$ denotes the total loading force, and $T_{hold}$ denotes the preload force.

It can be seen from equation (8) that the friction force exerted by the film on the rotor is proportional to the normal electrostatic adhesion force $F_a$, and the proportionality coefficient is related to the wrapping angle $\theta$ and the static friction coefficient $\mu_s$. When the electrostatic adsorption field is not established, there exists an initial preload force of $T_{hold}$. After the wrapping angle between the adhesive film and the rotor is fixed, the friction force exerted by the electrostatic adhesive film on the rotor depends only on the electrostatic adhesion force.

For the theoretical calculation of the voltage-dependent holding force, the effective contact area was determined from the half-wrapped geometry of Film B on the roller. With a Film B width of 50 mm and a roller diameter of 80 mm, the effective contact area was calculated as $A = l\pi R = 6283mm^2$. The dielectric spacing was taken as the measured Luxprint coating thickness ($d =$ $30\mu m)$. The static friction coefficient between the Luxprint-coated dielectric layer and the aluminum electrode film was independently measured as $\mu_s = 0.18$. These values were substituted into Eq. (8) to calculate the theoretical holding force.

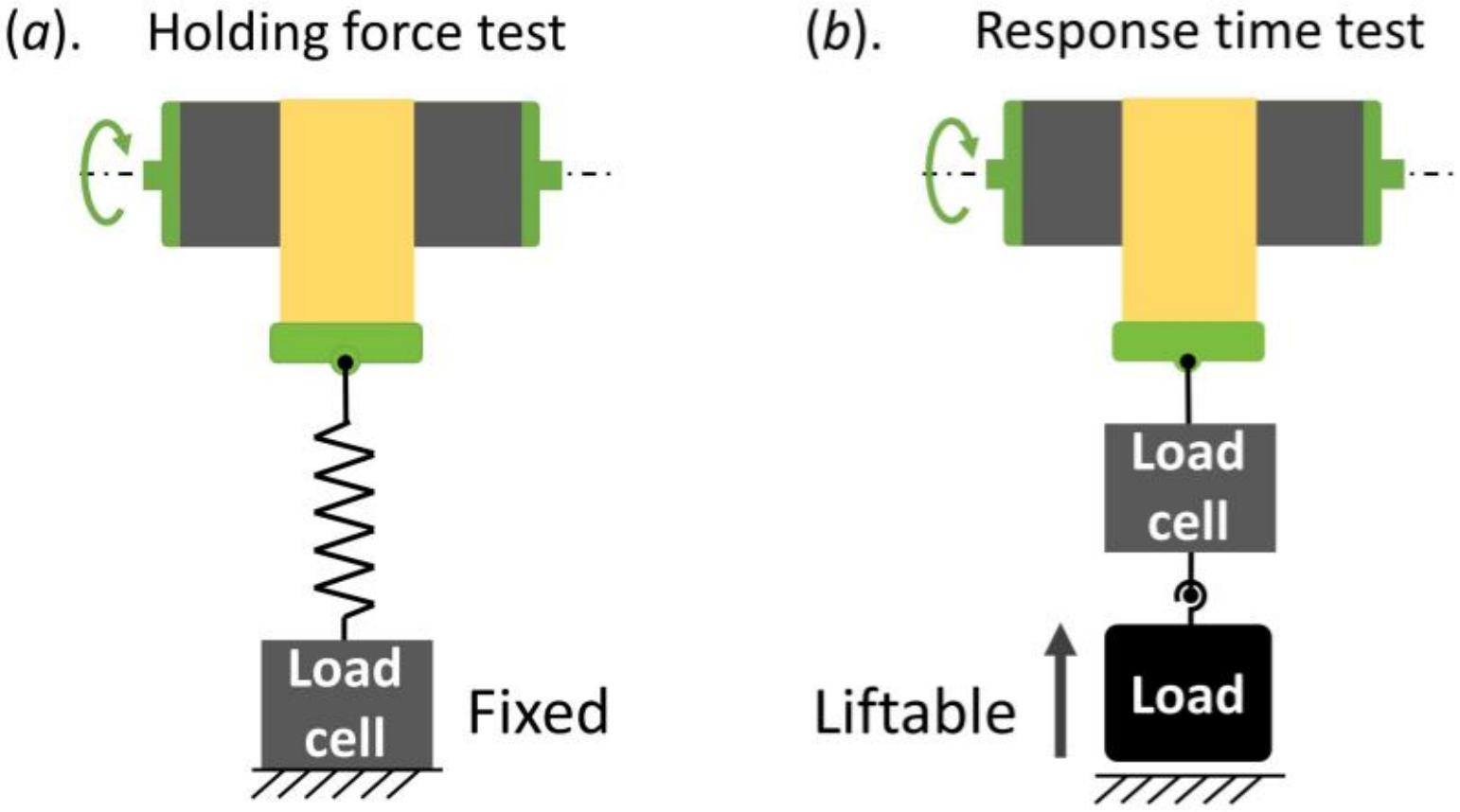

Fig.3. Illustration of the test setup. (a) Setup for the tests on the holding force. (b) Setup for the tests on the response time performance.

## III. Experimental Results and Discussion

### *A. Holding Force Test*

The maximum holding force of REAClutch is the maximum friction force caused by the electrostatic adhesion between the two film electrodes. To quantify this parameter, Film B was connected to a load cell (CZL-1012) via elastic bands, as illustrated in Fig. 3a. During testing, motor activation induced rotational motion. Initial conditions exhibited slippage of Film B against Film A, with interfacial friction governed solely by gravitational loading. Subsequent electrical energization of the EA clutch triggered immediate inter-electrode engagement, resulting in synchronous rotation of Film B with the drum roller. As depicted in Fig. 4a, force sensor measurements reveal an initial ascending phase to a peak holding force, followed by an abrupt reduction. This transition stems fundamentally from the exceedance of static friction limits: When the holding force surpasses the maximum static friction boundary, slippage initiates and dynamic friction supersedes the static regime. Crucially, this characteristic force-displacement profile remains consistent across all tested voltage levels, as validated by the comparative data in Fig. 4a.

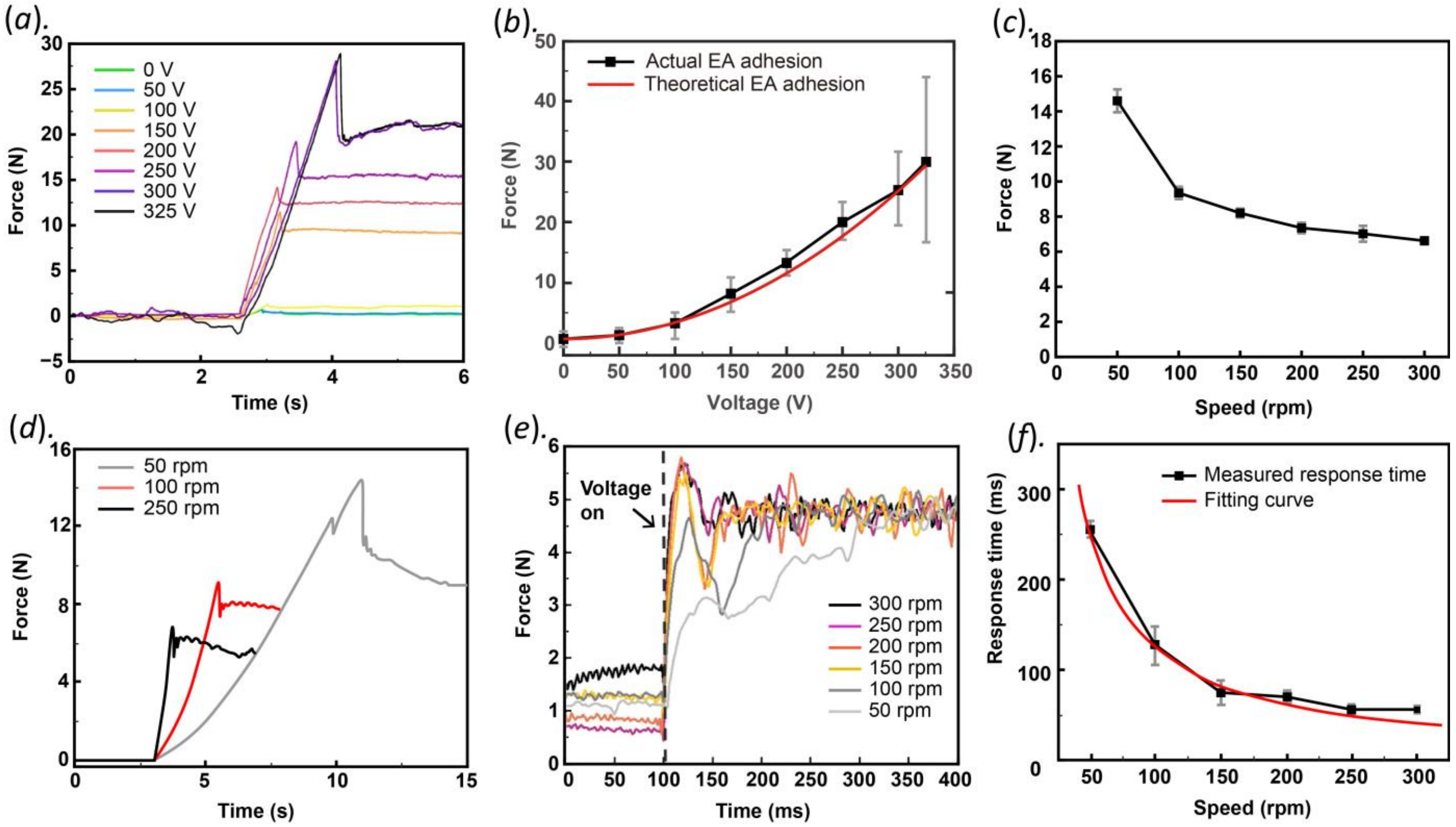

Fig.4. Experimental results. Holding force tests:(a) the measured holding force under different voltage, (b) the measured and theoretically calculated maximum holding force as a function of voltage, (c) the influence of the rotating speed of roller on the maximum holding force, (d) the measured holding force under three different rotating speed. Response tests:(e) the dynamic pulling force at different rotating speed of the roller, (f) the influence of the rotating speed of motor on the response time.

REAClutch was subjected to incremental voltage inputs (0-325 V) while measuring maximum holding force using the aforementioned methodology. During testing, the motor maintained a constant rotational speed of 100 rpm. Notably, dielectric breakdown occurred when voltages exceeded the 325 V threshold. Experimental data recorded at each voltage level (based on triplicate measurements) demonstrate that mean holding force escalates progressively from 1 N to approximately 30 N with increasing voltage, as substantiated by Fig. 4b. The theoretical holding force was calculated using the electrostatic adhesion model and the rotary friction transmission model described in Section II. The predicted force–voltage relationship agrees well with the experimental measurements, indicating that the proposed model captures the dominant voltage-dependent behavior of REAClutch. Minor residual deviations may arise from local contact nonuniformity, surface roughness, edge effects, and measurement uncertainty.

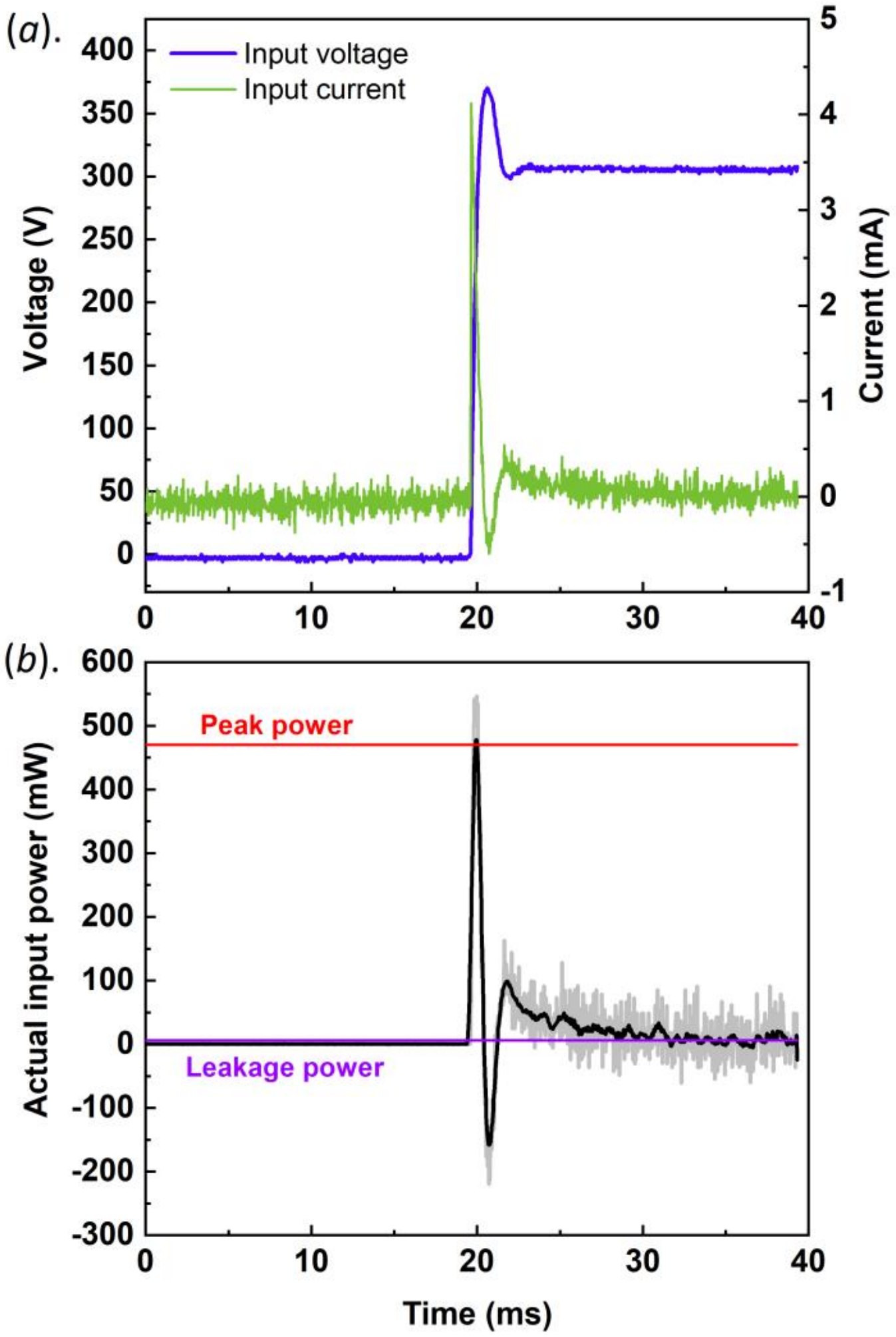

Fig.5. Power consumption of REAClutch. (a) the actual input voltage and current, (b) the actual input power.

A parametric investigation was conducted by systematically varying roller rotational speed (50-300 rpm) to evaluate its influence on maximum holding force. Under a constant 200 V excitation voltage, measurements revealed an inverse correlation between rotational velocity and clutch performance (force data presented in Fig. 4d). As quantified in Fig. 4c, the device maintains operational integrity beyond 300 rpm (corresponding to 24 mm/s linear velocity), while exhibiting a pronounced force degradation from 14.6 N at baseline speed to 6.6 N at maximum velocity. This performance attenuation is attributed primarily to interfacial dynamics at the adhesion contact. Elevated speeds prevent the floating film from achieving synchronous acceleration with the roller, resulting in static friction deficiency. Consequently, kinetic friction becomes the dominant engagement mechanism during high-speed operation, as shown in Fig. 4d.

## *B. Response Time Test*

System response time characterizes dynamic performance. To quantify the loading response, we applied a step voltage input to REAClutch while measuring dynamic tension through a force sensor connected in series between Film B and a 500 g test mass (configuration detailed in Fig. 3b). Under controlled testing conditions, the drum roller maintained constant rotation prior to the abrupt application of 200 V across the electrodes. Subsequent clutch engagement instantaneously actuated the suspended load. Resultant force profiles (Fig. 4e) reveal a 256 ms response latency at 50 rpm. Remarkably, increasing rotational velocity to 300 rpm reduced response time to 56 ms (Fig. 4f). Numerical modeling predicts and experimental observations confirm engagement-phase vibrations, inducing minor force fluctuations visible in Fig. 4e. Both response latency and vibration amplitudes are projected to decrease significantly through future structural reinforcement enhancing system stiffness.

## *C. Power Consumption*

To characterize the power consumption of REAClutch, a 300 V excitation voltage was applied while monitoring input voltage and current parameters. The instantaneous input power ($P$) was calculated via the fundamental relationship $P = UI$, where $U$ denotes input voltage and $I$ represents input current.

The data is shown in Fig. 5 after denoised by a simple average filter. When the voltage is applied to REAClutch, the power increases sharply. In a short period, the power reaches its peak value of 470 mW. Then the power gradually decreases, and after about 10 ms, the power stabilizes at the minimum value of 6 mW. This phenomenon can be explained by the fact that the EA clutch is intrinsically a capacitor. When the voltage is applied to the electrodes, the capacitor is charged. The charging current is large, resulting in large input power. The charge accumulated in the capacitor increases, and simultaneously the charging current decreases. The input current decreases to the minimum (leakage current of the capacitor), and the power of REAClutch maintain the minimum (leakage power) until the power is applied again. Therefore, REAClutch consumes low power (only 6 mW) during its engagement, which is favorable for wearable devices.

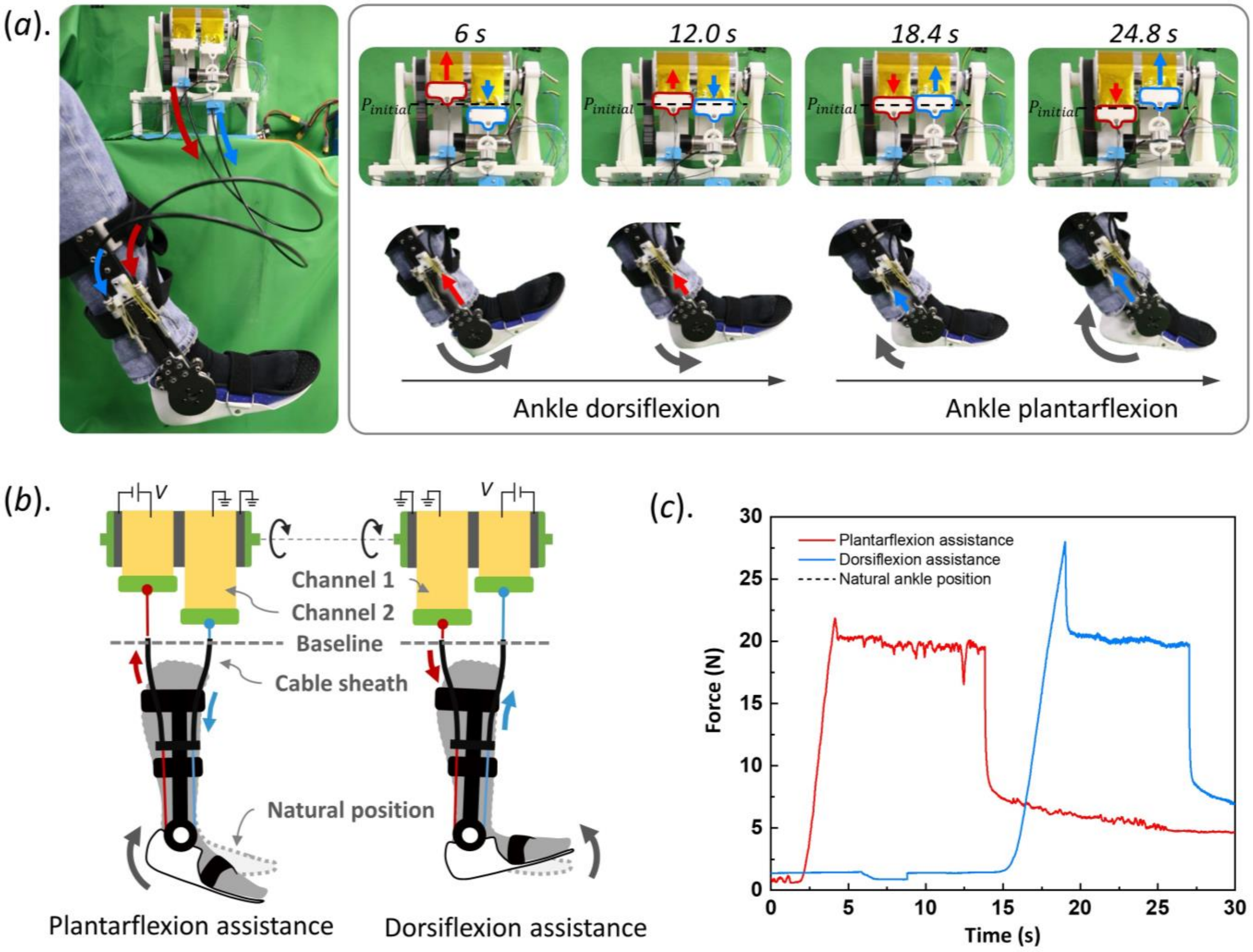

Fig.6. Application in assistive ankle exoskeleton. (a)The snapshots of the demonstration of the ankle exoskeleton assistance integrating REAClutch; (b) the principle of the ankle exoskeleton driven by REAClutch; (c) the driving force provided by the REAClutch.

## *D. Application on Wearable Robotic Devices*

Biomechanical validation was conducted using REAClutch-driven ankle exoskeleton hardware deployed on human subject limbs, demonstrating potential scalability for wearable robotic applications (see Fig. 6a). This study was approved by the Southern University of Science and Technology, Human Participants Ethics Committee (20190004) and received ethics approval from the relevant human participants ethics committee. Written informed consent was obtained from all individual participants prior to their inclusion in the study.

The ankle exoskeleton is mainly composed of a rotatory hinge mounted on the human ankle joint. The rotatory hinge is driven by two nylon threads (see Fig. 6b). The nylon threads pass through the Bowden tubes and are connected to the REAClutch. We put two film electrodes onto the roller drum to form a two-channel clutch. When the voltage is applied to channel 1 and the voltage of channel 2 is off, REAClutch pulls the nylon thread of channel 1 up. Hence, the rotatory hinge and the human ankle joint will also rotate clockwise, and the nylon thread of channel 2 will be pulled down. Inversely, when channel 2 is activated (the voltage is on) and channel 1 is inactivated (power off), the rotatory hinge and the human ankle joint will rotate anticlockwise. The ankle exoskeleton achieves plantarflexion assistance and dorsiflexion assistance, respectively. We can change the activation state of channels to control the movement of the rotatory hinge and then realize the controllable exoskeleton movement mode. The rotating speed of the motor was constant at 100 rpm. We measured and recorded the actual driving force. The results of the experiment are shown in Fig. 6c. REAClutch can provide a force of more than 20 N to drive the ankle exoskeleton.

This experimental configuration employs a single REAClutch unit to sequentially drive two independent loads, enabling bimodal motion states within an ankle exoskeleton system. In contrast to traditional EA clutches exhibiting single-output limitations, the proposed design achieves parallel integration with selective load actuation. This functional capability critically reduces robotic actuator count and system mass, thereby addressing the primary weight constraints that govern wearable robotic device efficacy.

## IV. CONCLUSION

This work introduces a rotatory electrostatic adhesive clutch (REAClutch) featuring exceptional lightweight construction (60 g), ultralow power consumption (6 mW), and minimal manufacturing cost (approximately $6.2). The device delivers over 60 N of holding force for load actuation while enabling theoretically infinite displacement independence between clutch components, with a rapid 56 ms response time. Preliminary validation trials demonstrate successful integration into an ankle exoskeleton platform, highlighting its applicability across wearable robotics, haptic interfaces, and mobile robotic systems.

Future research will focus on three primary objectives: (1) enhancing maximum holding force capacity; (2) structural optimization for spatial efficiency and mass reduction; and (3) material innovation through dielectric layer refinement, specifically via advanced dielectric material selection and thickness optimization, to amplify clutch performance metrics.